\documentclass[runningheads]{llncs}

\usepackage[T1]{fontenc}
\usepackage{graphicx,verbatim}
\usepackage{xcolor}
\usepackage{amsmath}
\usepackage{amsfonts}
\usepackage[section]{placeins}
\usepackage{booktabs}

\begin{document}

\title{From Undersampled to Diagnostic:
Flow-Translated Embeddings for Knee Pathology Classification in Accelerated MRI}


\author{
Liron Ashlag$^{\dagger}$\orcidID{0009-0003-1038-5020}
\and
Noa Cahan$^{\dagger}$\orcidID{0000-0002-7264-9541}
\and
Hayit Greenspan\orcidID{0000-0001-6908-7552}
}

\authorrunning{L. Ashlag et al.}

\institute{
Faculty of Engineering, Tel Aviv University, Tel-Aviv, Israel\\
\email{lirone9@gmail.com}
}

\maketitle

\begingroup
\renewcommand{\thefootnote}{\fnsymbol{footnote}}
\footnotetext[4]{These authors contributed equally to this work.}
\endgroup

\begin{abstract}
Accelerated magnetic resonance imaging (MRI) reduces acquisition time but can degrade clinically relevant image information, potentially affecting downstream diagnosis. In this work, we study knee pathology classification from highly undersampled MRI, focusing on multiple clinically relevant findings including meniscus tear, cartilage pathology, and anterior cruciate ligament (ACL) abnormality. Rather than reconstructing fully sampled images or training task-specific classifiers directly on degraded inputs, we propose KNEE: Knowledge-guided Neural Embedding Enhancement, a latent-space framework for recovering diagnostic representations from undersampled MRI. KNEE learns a flow-based transformation that maps undersampled embeddings into the diagnostic embedding space of fully sampled MRI, enabling downstream classification using representations that better preserve pathology-relevant information. We evaluate KNEE on accelerated knee MRI across multiple pathology classification tasks and compare it with classifiers operating directly on undersampled representations as well as alternative embedding translation methods. Our results demonstrate that KNEE provides an effective alternative to image reconstruction, preserving diagnostic performance under aggressive undersampling while avoiding the computational cost of reconstructing high-quality images.

\end{abstract}

\section{Introduction}

Magnetic resonance imaging (MRI) is central to the assessment of knee pathologies, including meniscal injuries, cartilage abnormalities, and anterior cruciate ligament (ACL) abnormalities, due to its excellent soft-tissue contrast. However, MRI acquisition is relatively slow and expensive. Long scan times can increase patient discomfort, reduce scanner throughput, and introduce motion artifacts. Accelerated MRI mitigates these limitations by acquiring only a subset of k-space measurements, enabling shorter examinations and potentially improving scanner efficiency.

\begin{figure}
    \centering
    \begin{minipage}{0.31\textwidth}
        \centering
        \includegraphics[width=\textwidth]{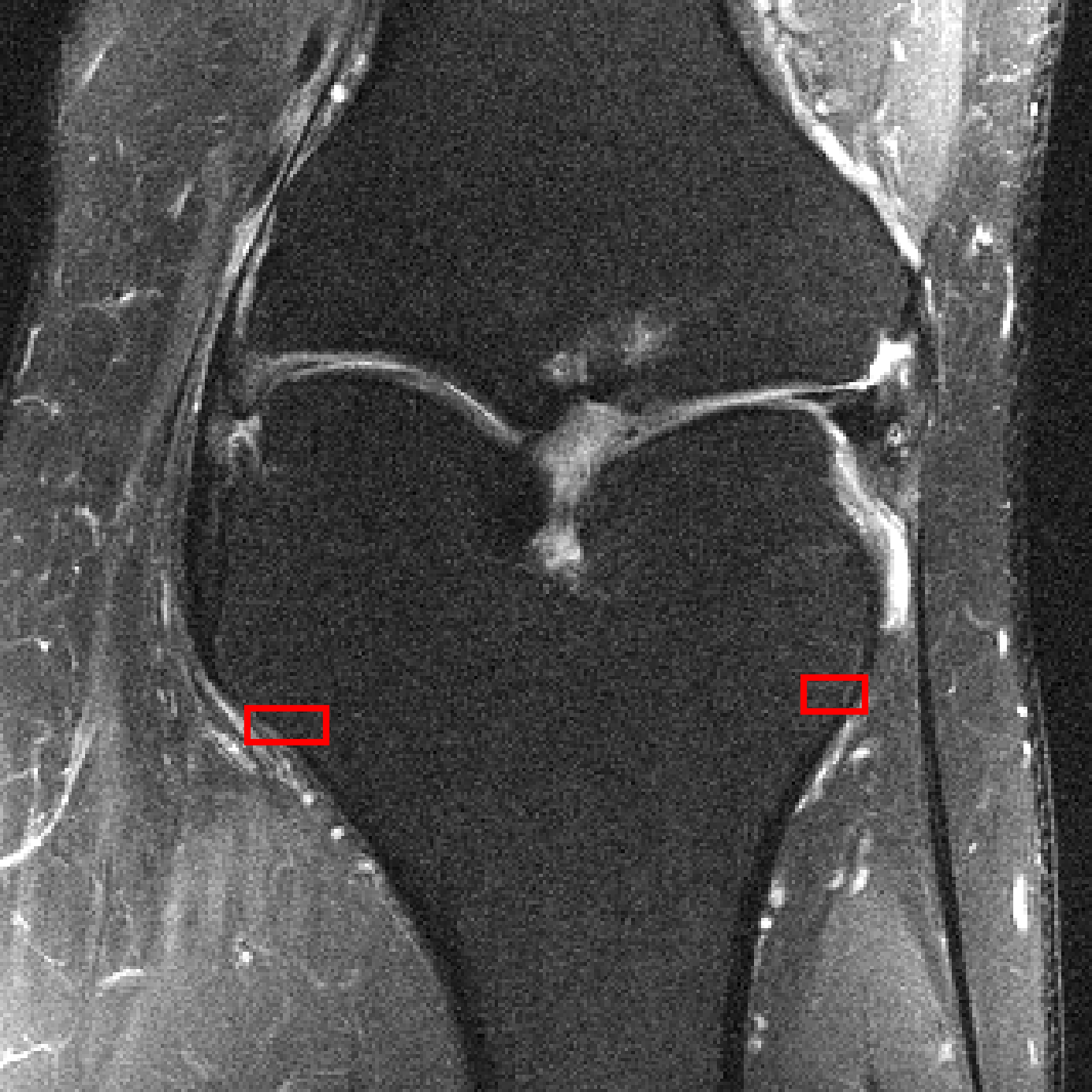}
        \centerline{(a) Fully sampled MRI}
    \end{minipage}
    \hfill
    \begin{minipage}{0.31\textwidth}
        \centering
        \includegraphics[width=\textwidth]{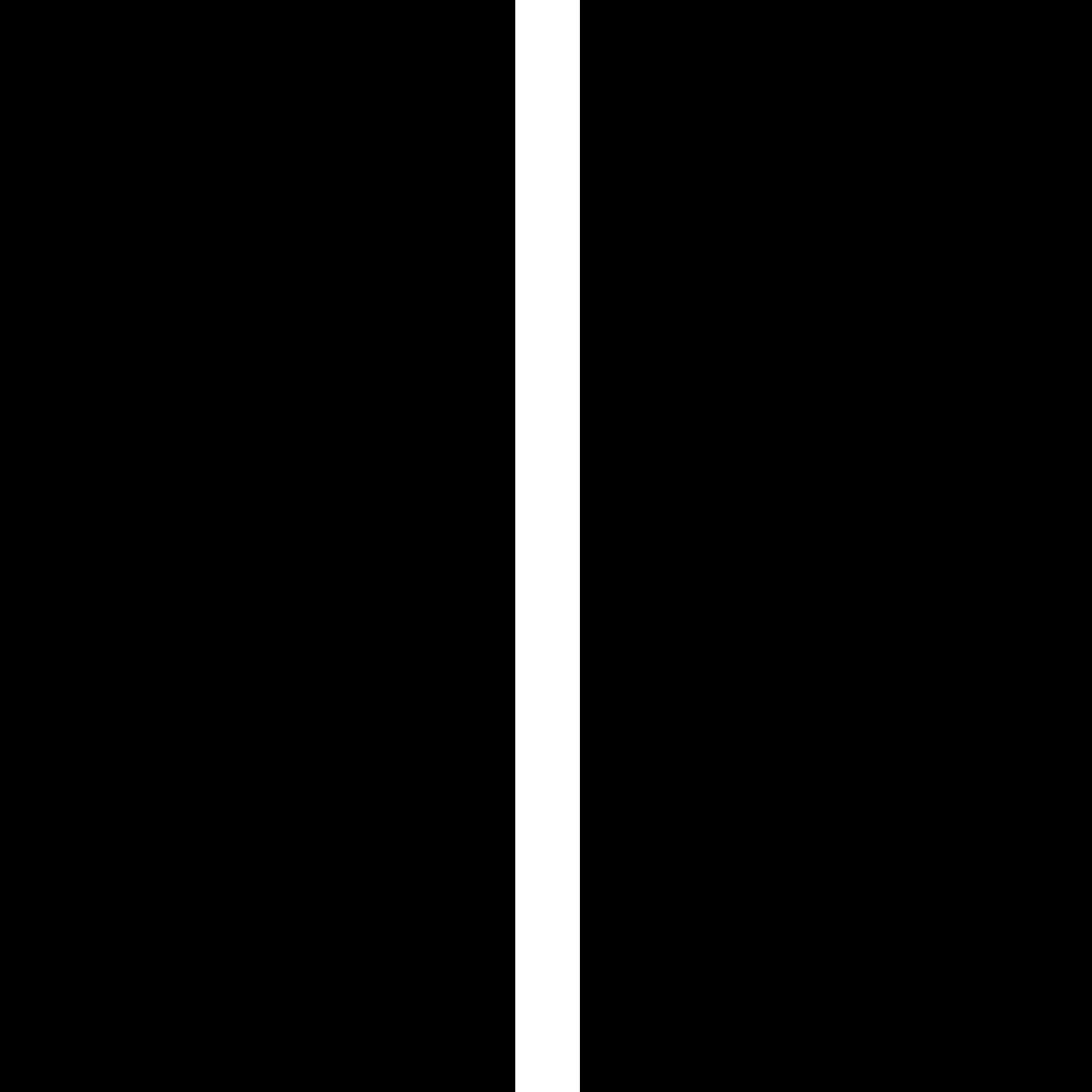}
        \centerline{(b) 5\% center mask}
    \end{minipage}
    \hfill
    \begin{minipage}{0.31\textwidth}
        \centering
        \includegraphics[width=\textwidth]{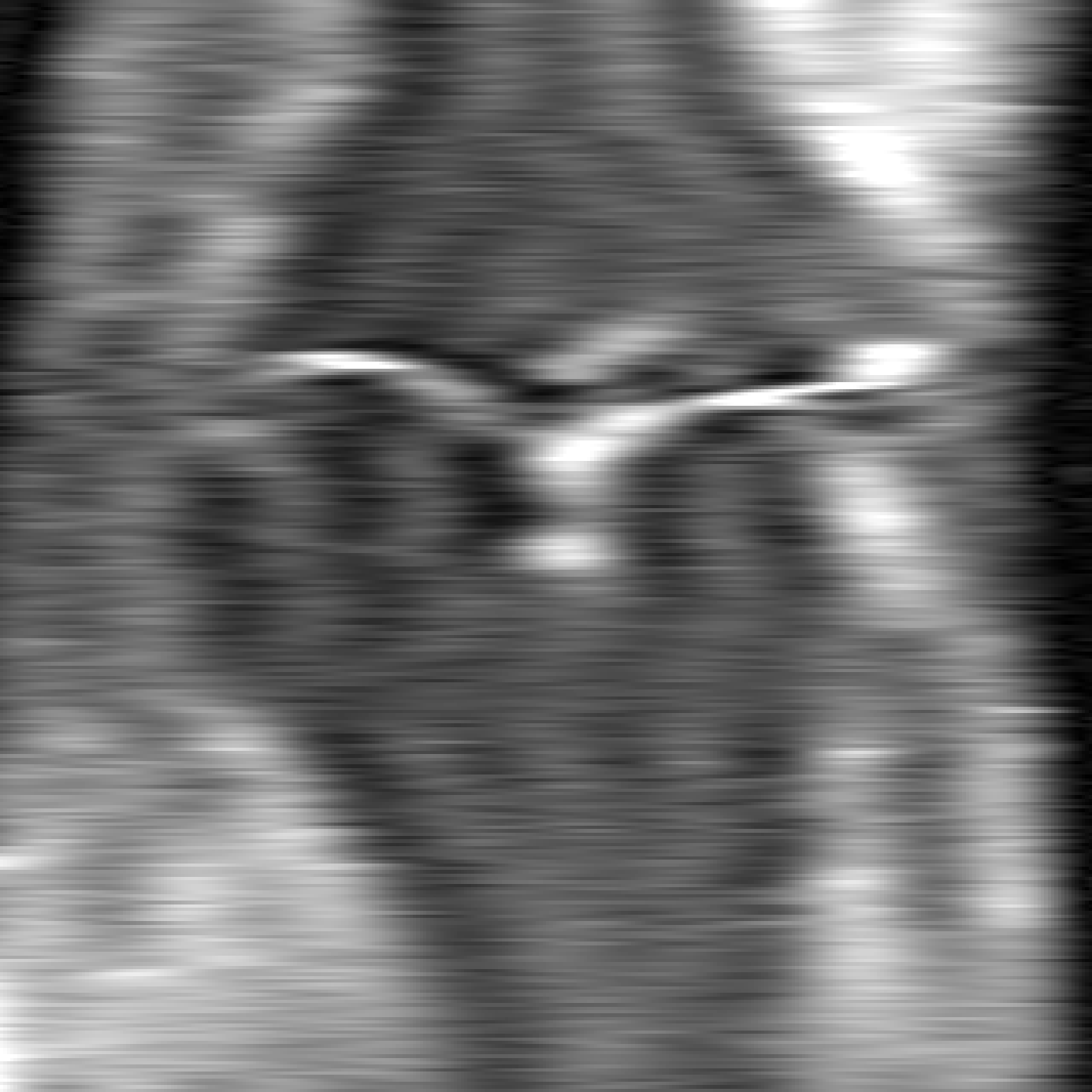}
        \centerline{(c) Undersampled MRI}
    \end{minipage}
    \caption{Example of aggressive MRI undersampling for knee pathology classification.
    (a) Fully sampled knee MRI slice with a meniscus tear annotation.
    (b) Sampling mask retaining only the central $5\%$ of k-space frequencies.
    (c) Corresponding undersampled image reconstructed from the retained low-frequency measurements.
    The loss of high-frequency information makes direct pathology classification from the undersampled image challenging.}
    \label{fig:undersampling_example}
\end{figure}

Aggressive undersampling, however, can remove or distort clinically relevant information. This is particularly challenging for knee MRI, where diagnostic findings such as meniscal tears, cartilage defects, and ACL abnormalities may be subtle and spatially localized. Figure~\ref{fig:undersampling_example} illustrates this challenge: using only the central $5\%$ of k-space substantially degrades the image appearance, making pathology classification from the undersampled scan difficult.

Deep learning methods for accelerated MRI often focus on image-domain reconstruction, aiming to recover fully sampled images from undersampled measurements before clinical interpretation. Recent studies have evaluated deep learning reconstructed or super-resolved accelerated knee MRI in clinically relevant settings, including radiologist detection of meniscal abnormalities and arthroscopy-validated assessment~\cite{konovalova2025meniscal,walter2025deep}. However, improved image fidelity does not always directly translate into optimal performance for downstream diagnostic tasks. For classification, an alternative is to operate in a learned representation space and recover task-relevant information without explicitly reconstructing the full image.

In this work, we propose KNEE: Knowledge-guided Neural Embedding Enhancement, a latent-space framework for recovering diagnostic information from accelerated MRI. Rather than reconstructing fully sampled images, KNEE learns a flow-based transformation that maps embeddings extracted from undersampled MRI into the diagnostic representation space of fully sampled acquisitions, allowing classifiers trained on high-quality MRI to operate directly on accelerated scans. By recovering task-relevant information instead of image appearance, KNEE preserves diagnostic performance while avoiding the computational cost of image reconstruction. We evaluate KNEE on the knee subset of fastMRI+~\cite{fastMRIplus}, which provides clinical pathology annotations for the fastMRI dataset~\cite{zbontar2018fastMRI}, across three clinically relevant classification tasks: meniscus tear, cartilage pathology, and anterior cruciate ligament (ACL) abnormality.

\section{Related Work}

\subsection{Accelerated MRI Reconstruction and Knee MRI Classification}

Accelerated MRI reduces scan time by undersampling k-space and reconstructing images from incomplete measurements. Classical methods include compressed sensing and parallel imaging, while recent deep learning approaches learn reconstruction models that improve image quality under aggressive undersampling~\cite{walter2025deep}. Most classification methods operate on fully sampled or reconstructed images. However, reconstruction models are typically optimized for image fidelity, which does not necessarily translate into improved downstream diagnostic performance or improved clinical interpretation by radiologists~\cite{konovalova2025meniscal}. In accelerated MRI, undersampling artifacts may obscure subtle and localized pathology-related features, motivating approaches that preserve diagnostic information rather than optimizing reconstruction quality alone.

\subsection{Accelerated MRI for Downstream Diagnosis}
Several recent works have moved beyond reconstruction quality and studied accelerated MRI in the context of downstream diagnosis. Image-less Active Sampling formulates MRI acquisition as a diagnostic sampling problem and evaluates meniscus tear classification directly from actively selected measurements~\cite{du2024imageless}. Active Sampling for MRI-based Sequential Decision Making extends this direction to sequential acquisition policies for pathology classification~\cite{du2025active}. These methods focus on optimizing the acquisition process for diagnostic prediction, whereas KNEE addresses a complementary problem by recovering diagnostic representations from undersampled MRI after acquisition, without requiring image reconstruction.

\section{Method}

\subsection{Recovering Diagnostic Representations}

Accelerated MRI reduces acquisition time by undersampling k-space, but often removes subtle image information that is important for diagnosing knee pathologies. Rather than reconstructing a fully sampled image, we instead recover the diagnostic representation that would have been extracted from the corresponding fully sampled acquisition.

Given paired undersampled and fully sampled MRI slices $(x_u,x_f)$, we extract latent representations using pretrained encoders

\begin{equation}
z_u = E_u(x_u), \qquad
z_f = E_f(x_f),
\end{equation}

where $z_u,z_f\in\mathbb{R}^{d}$. KNEE learns a mapping from undersampled representations into the diagnostic embedding space of fully sampled MRI, allowing classifiers trained on high-quality acquisitions to operate directly on accelerated scans without reconstructing the image.

\begin{figure}[t]
    \centering
    \includegraphics[width=\textwidth]{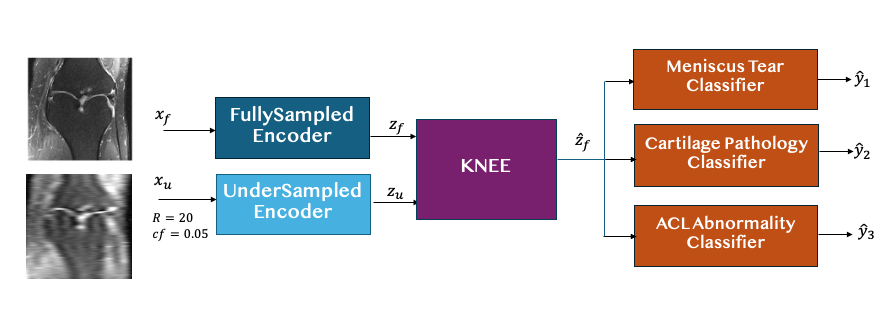}
    \caption{
    Overview of KNEE. During training, paired undersampled ($x_u$) and fully sampled ($x_f$) MRI scans are encoded into latent representations $z_u$ and $z_f$, respectively. KNEE learns a flow-based recovery model that maps undersampled embeddings into recovered diagnostic embeddings $\hat{z}_f$ using paired supervision. The recovered embeddings are then evaluated by a task-specific classifier for binary knee pathology prediction, including meniscus tear, cartilage pathology, and ACL abnormality. During inference, only the undersampled MRI scan is available, and its recovered representation is directly classified using the classifier trained on fully sampled MRI.
    }
    \label{fig:framework}
\end{figure}

Figure~\ref{fig:framework} provides an overview of the proposed framework.

\subsection{Learning the Recovery Model}

We formulate representation recovery as a continuous transformation between undersampled and fully sampled embedding spaces using symmetric flow matching. Given paired embeddings $(z_u,z_f)$, Gaussian noise variables $\xi_u,\xi_f\sim\mathcal{N}(0,I)$, and a time variable $t\sim\mathcal{U}[0,1]$, we define the interpolation paths

\begin{align}
z_f^{(t)} &= (1-t)\xi_f + tz_f,\\
z_u^{(t)} &= (1-t)z_u + t\xi_u.
\end{align}

A neural network learns the corresponding velocity field by minimizing the standard flow matching objective

\begin{equation}
\mathcal{L}_{flow}
=
\mathbb{E}
\left[
\left\|
v_\theta-v^\star
\right\|_2^2
\right],
\end{equation}

where $v^\star$ denotes the target velocity field induced by the interpolation process. During inference, the learned dynamics are numerically integrated to generate a recovered diagnostic embedding conditioned on the observed undersampled representation. The velocity field is parameterized by a lightweight multilayer perceptron (MLP) with sinusoidal time embeddings.


\subsection{Diagnostic Supervision}

The flow objective aligns the global embedding distributions but does not explicitly preserve patient-specific diagnostic information. To encourage faithful recovery of clinically relevant features, we complement it with three auxiliary objectives: an embedding reconstruction loss, a cosine similarity loss, and a logit consistency loss computed using a frozen classifier trained on fully sampled MRI.

The complete optimization objective is

{\small
\begin{equation}
\mathcal{L}
=
\mathcal{L}_{flow}
+
\lambda_{rec}\|\hat{z}_f-z_f\|_2^2
+
\lambda_{cos}\left(1-\frac{\langle\hat{z}_f,z_f\rangle}{\|\hat{z}_f\|_2\|z_f\|_2}\right)
+
\lambda_{logit}\|C(\hat{z}_f)-C(z_f)\|_2^2.
\end{equation}
}

The reconstruction term preserves instance-level correspondence, cosine similarity encourages semantic alignment, and logit consistency ensures compatibility with the diagnostic decision boundary learned from fully sampled MRI.


\subsection{Inference for Knee Pathology Classification}

A pathology classifier is trained exclusively on embeddings extracted from fully sampled MRI. During inference, only the undersampled MRI scan is available. Its embedding is transformed into the recovered diagnostic representation and directly evaluated by the classifier,

\begin{equation}
\hat{y}=C\!\left(T_\theta(z_u)\right).
\end{equation}

KNEE therefore performs pathology classification directly from accelerated MRI without reconstructing a fully sampled image, instead recovering a latent representation that is compatible with classifiers trained on high-quality acquisitions.

\section{Experiments}

\paragraph{Dataset and Pathology Labels.}
We evaluate KNEE on fastMRI+ knee MRI data~\cite{fastMRIplus}. fastMRI+ extends fastMRI~\cite{zbontar2018fastMRI} with expert pathology annotations. We consider three binary slice-level classification tasks: meniscus tear, cartilage pathology, and anterior cruciate ligament (ACL) abnormality. For each task, slices are labeled by pathology presence, and non-annotated slices from positive scans are excluded during training to avoid treating them as negatives. Validation and test performance are reported using the official fastMRI split.

\paragraph{Undersampling Setup.}
To simulate accelerated MRI acquisition, fully sampled k-space data are retrospectively undersampled by retaining only the central $5\%$ of phase-encoding frequencies, corresponding to an acceleration factor of $R=20$ and a center fraction of $0.05$. Embeddings extracted from undersampled MRI serve as input to KNEE, while embeddings extracted from the corresponding fully sampled MRI provide the supervision during training.

\paragraph{Baselines.}
We compare KNEE with several reference methods. As upper and lower performance bounds, we evaluate classifiers trained on fully sampled and undersampled MRI embeddings, respectively. We further compare against prior methods for accelerated MRI pathology classification using the authors' publicly released implementations under our experimental protocol. Finally, we compare with representative latent-space recovery approaches, including linear regression, which learns a linear mapping between undersampled and fully sampled embeddings; canonical correlation analysis (CCA)~\cite{hotelling1936cca}, which projects paired embeddings into maximally correlated subspaces; multilayer perceptron (MLP) regression, which learns a nonlinear embedding mapping; conditional variational autoencoders (CVAE)~\cite{sohn2015cvae}, which model the conditional distribution of target embeddings; and a contrastive learning baseline~\cite{chen2020simple} that aligns paired undersampled and fully sampled embeddings using a contrastive objective.

\paragraph{Implementation Details.}
For each pathology task, we use a ResNet50 backbone initialized from pretrained weights and fine-tune it for binary knee pathology classification. The network is trained to classify MRI slices according to the task-specific labels, and the feature representation before the final classification layer is used as the embedding. We train separate classifiers for fully sampled and undersampled inputs, producing fixed-dimensional embeddings for the target and source domains, respectively. The embedding translation model is a fully connected network trained on paired undersampled and fully sampled embeddings. During training, paired embeddings are used to learn the mapping from the undersampled representation space to the fully sampled representation space using the symmetric flow matching objective and auxiliary alignment losses. Hyperparameters are selected based on validation AUC.

\paragraph{Evaluation Metrics.}
We evaluate classification performance using the area under the receiver operating characteristic curve (AUC). AUC is reported separately for each pathology task: meniscus tear, cartilage pathology, and ACL abnormality.
\section{Results}

\subsection{Main Classification Results}

Table~\ref{tab:combined_auc_comparison} compares KNEE with classifiers trained on fully sampled and undersampled MRI, prior accelerated MRI classification methods, and representative latent-space recovery approaches across the three knee pathology tasks. Area under the ROC curve (AUC) is used as the primary evaluation metric.

The fully sampled classifier provides an upper performance bound, whereas the undersampled classifier quantifies the loss in diagnostic performance caused by aggressive undersampling. KNEE consistently improves over direct classification from undersampled MRI across all pathology tasks, with the largest gain observed for ACL abnormality. Compared with prior accelerated MRI methods, KNEE achieves the highest AUC on all applicable tasks. Among the latent-space recovery baselines, KNEE is competitive for meniscus tear and cartilage pathology and achieves the best performance for ACL abnormality.

\begin{table}
\caption{AUC comparison across knee pathology tasks. $\Delta$AUC denotes the improvement of KNEE over the undersampled classifier.}
\label{tab:combined_auc_comparison}
\centering
\begin{tabular}{lccc}
\toprule
Method & Meniscus Tear & Cartilage Pathology & ACL Abnormality \\
\specialrule{0.9pt}{2pt}{2pt}
Fully sampled classifier & 0.96 & 0.91 & 0.90 \\
Undersampled classifier & 0.88 & 0.79 & 0.68 \\
\midrule
Image-less AS~\cite{du2024imageless} & 0.72 & -- & -- \\
Active Sampling~\cite{du2025active} & -- & 0.83 & 0.75 \\
\midrule
Linear regression & 0.90 & 0.85 & 0.76 \\
Conditional VAE & 0.88 & 0.79 & 0.70 \\
CCA & 0.85 & 0.83 & 0.80 \\
MLP regression & 0.84 & 0.85 & 0.68 \\
Contrastive & 0.74 & 0.76 & 0.60 \\
\specialrule{0.9pt}{2pt}{2pt}
KNEE & \textbf{0.91} & \textbf{0.86} & \textbf{0.86} \\
$\Delta$AUC  & +0.03 (+3.4\%) & +0.07 (+8.9\%) & +0.18 (+26.5\%) \\
\bottomrule
\end{tabular}

\vspace{2pt}
\parbox{0.9\linewidth}{\footnotesize
All AUC results are statistically significant according to the DeLong ROC test ($p \leq 0.05$).
}
\end{table}

\subsection{Effect of Undersampling Configuration}

To evaluate robustness under different acceleration settings, we compare meniscus tear classification across three undersampling configurations. Table~\ref{tab:meniscus_sampling} shows that KNEE improves over direct undersampled classification in all settings, with the largest gain under the most aggressive configuration, where only central k-space frequencies are retained.

\begin{table}
\caption{Meniscus tear classification performance across different undersampling configurations. $\Delta$AUC denotes the improvement of KNEE over the undersampled MRI classifier. Relative improvement is shown in parentheses.}
\label{tab:meniscus_sampling}
\centering
\setlength{\tabcolsep}{10pt}
\begin{tabular}{lccc}
\toprule
Sampling & Undersampled & KNEE & $\Delta$AUC \\
\specialrule{0.9pt}{2pt}{2pt}
Fully sampled (Oracle) & \multicolumn{3}{c}{0.96} \\
\specialrule{0.9pt}{2pt}{2pt}
$R=20$, CF=$0.00$ & 0.76 & 0.85 & +0.09 (+11.8\%) \\
$R=16$, CF=$0.04$ & 0.86 & 0.90 & +0.04 (+4.7\%) \\
$R=20$, CF=$0.05$ & 0.88 & 0.91 & +0.03 (+3.4\%) \\
\bottomrule
\end{tabular}
\end{table}

\subsection{t-SNE Visualization of the Embedding Space}

We use t-SNE~\cite{vanDerMaaten2008tsne} to visualize the embedding space for cartilage pathology classification before and after training. We compare embeddings extracted from undersampled MRI ($z_u$), the recovered diagnostic embeddings ($\hat{z}_f=T_\theta(z_u)$), and embeddings extracted from the corresponding fully sampled MRI ($z_f$).

\begin{figure}
    \centering
    \includegraphics[width=0.48\textwidth]{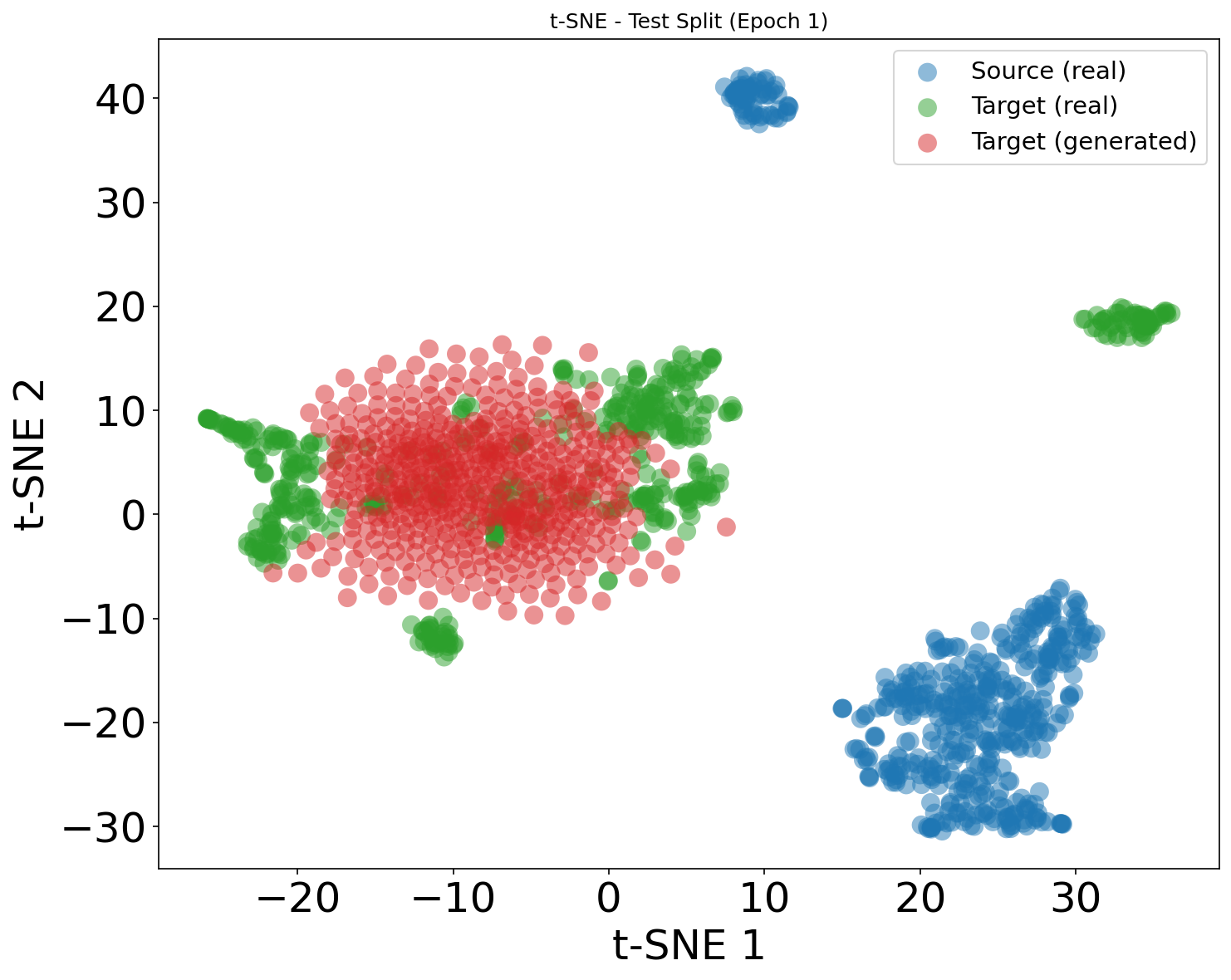}
    \includegraphics[width=0.48\textwidth]{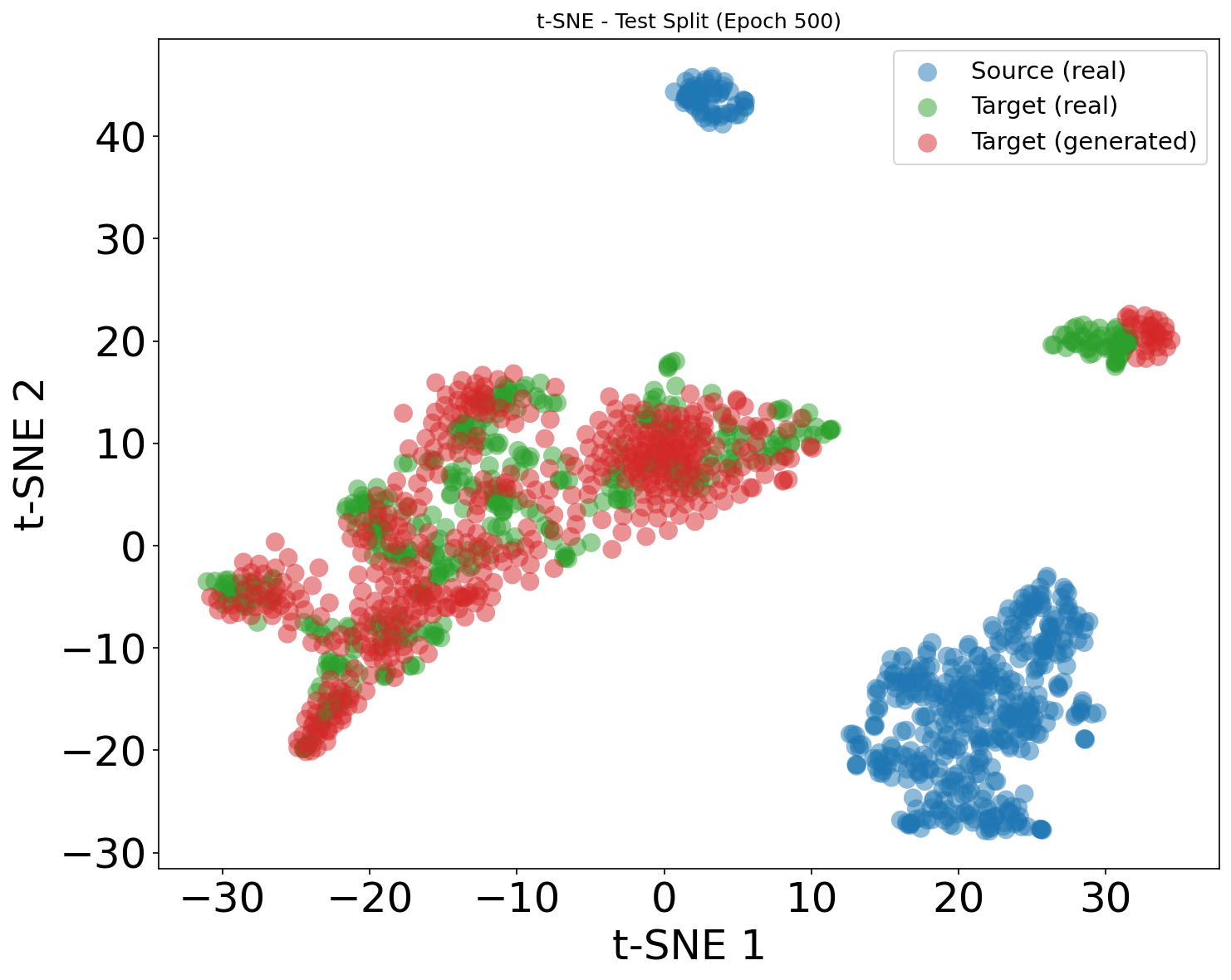}
    \caption{t-SNE visualization of the embedding space for cartilage pathology classification before and after training. Left: beginning of training. Right: after training. Embeddings extracted from fully sampled MRI ($z_f$) are shown in green, recovered diagnostic embeddings ($\hat{z}_f$) in red, and embeddings extracted from undersampled MRI ($z_u$) in blue.}
    \label{fig:tsne_training}
\end{figure}

Figure~\ref{fig:tsne_training} shows that, after training, the recovered embeddings become substantially better aligned with the fully sampled embedding distribution. This suggests that KNEE effectively recovers diagnostic representations from aggressively undersampled MRI while preserving the semantic structure of the fully sampled embedding space.

\section{Conclusion}
We presented KNEE: Knowledge-guided Neural Embedding Enhancement, a latent-space framework for recovering diagnostic representations from accelerated MRI for knee pathology classification. Instead of reconstructing fully sampled images, KNEE recovers diagnostic representations directly from undersampled MRI, enabling classifiers trained on high-quality acquisitions to operate on accelerated scans. Across meniscus tear, cartilage pathology, and ACL abnormality classification, KNEE improves diagnostic performance under aggressive undersampling, demonstrating the promise of latent-space diagnostic recovery as an alternative to image reconstruction.
%
%

\bibliographystyle{splncs04}
\bibliography{mybib}

@misc{zbontar2018fastMRI,
    title={{fastMRI}: An Open Dataset and Benchmarks for Accelerated {MRI}},
    author={Jure Zbontar and Florian Knoll and Anuroop Sriram and Tullie Murrell and Zhengnan Huang and Matthew J. Muckley and Aaron Defazio and Ruben Stern and Patricia Johnson and Mary Bruno and Marc Parente and Krzysztof J. Geras and Joe Katsnelson and Hersh Chandarana and Zizhao Zhang and Michal Drozdzal and Adriana Romero and Michael Rabbat and Pascal Vincent and Nafissa Yakubova and James Pinkerton and Duo Wang and Erich Owens and C. Lawrence Zitnick and Michael P. Recht and Daniel K. Sodickson and Yvonne W. Lui},
    journal = {ArXiv e-prints},
    archivePrefix = "arXiv",
    eprint = {1811.08839},
    year={2018}
}

@article{fastMRIplus,
	author = {Zhao, Ruiyang and Yaman, Burhaneddin and Zhang, Yuxin and Stewart, Russell and Dixon, Austin and Knoll, Florian and Huang, Zhengnan and Lui, Yvonne W. and Hansen, Michael S. and Lungren, Matthew P.},
	journal = {Scientific Data},
	number = {1},
	pages = {152},
	title = {fastMRI+, Clinical pathology annotations for knee and brain fully sampled magnetic resonance imaging data},
	volume = {9},
	year = {2022}}

@article{vanDerMaaten2008tsne,
  title={Visualizing Data using t-SNE},
  author={van der Maaten, Laurens and Hinton, Geoffrey},
  journal={Journal of Machine Learning Research},
  volume={9},
  number={86},
  pages={2579--2605},
  year={2008}
}

@inproceedings{du2024imageless,
  title={The MRI Scanner as a Diagnostic: Image-less Active Sampling},
  author={Du, Yuning and Dharmakumar, Rohan and Tsaftaris, Sotirios A.},
  booktitle={International Conference on Medical Image Computing and Computer-Assisted Intervention},
  year={2024},
  note={arXiv:2406.16754}
}

@article{du2025active,
  title={Active Sampling for MRI-based Sequential Decision Making},
  author={Du, Yuning and Liu, Jingshuai and Dharmakumar, Rohan and Tsaftaris, Sotirios A.},
  journal={arXiv preprint arXiv:2505.04586},
  year={2025}
}

@article{konovalova2025meniscal,
  title={Improving radiologist detection of meniscal abnormality on undersampled, deep learning reconstructed knee MRI},
  author={Konovalova, Natalia and Tolpadi, Aniket and Liu, Felix and Akkaya, Zehra and Luitjens, Johanna and Gassert, Felix and Giesler, Paula and Bhattacharjee, Rupsa and Han, Misung and Bahroos, Emma and Majumdar, Sharmila and Pedoia, Valentina},
  journal={Radiology Advances},
  volume={2},
  number={2},
  pages={umaf015},
  year={2025},
}

@article{walter2025deep,
  title={Deep Learning Superresolution for Simultaneous Multislice Parallel Imaging-Accelerated Knee MRI Using Arthroscopy Validation},
  author={Walter, Sven S. and Vosshenrich, Jan and Cantarelli Rodrigues, Tatiane and Dalili, Danoob and Fritz, Benjamin and Kijowski, Richard and Park, Eun Hae and Serfaty, Aline and Stern, Steven E. and Brinkmann, Inge and Koerzdoerfer, Gregor and Fritz, Jan},
  journal={Radiology},
  volume={314},
  pages={e241249},
  year={2025},
}

@article{hotelling1936cca,
  title={Relations Between Two Sets of Variates},
  author={Hotelling, Harold},
  journal={Biometrika},
  volume={28},
  number={3-4},
  pages={321--377},
  year={1936}
}

@inproceedings{sohn2015cvae,
  title={Learning Structured Output Representation using Deep Conditional Generative Models},
  author={Sohn, Kihyuk and Lee, Honglak and Yan, Xinchen},
  booktitle={Advances in Neural Information Processing Systems (NeurIPS)},
  year={2015}
}

@inproceedings{chen2020simple,
  title={A Simple Framework for Contrastive Learning of Visual Representations},
  author={Chen, Ting and Kornblith, Simon and Norouzi, Mohammad and Hinton, Geoffrey},
  booktitle={International Conference on Machine Learning (ICML)},
  year={2020}
}

\end{document}